\documentclass[letterpaper, 10 pt, conference]{ieeeconf}
\IEEEoverridecommandlockouts
\newif\ifanonymous
\anonymousfalse

\usepackage{cite}
\usepackage{amsmath}
\usepackage{amssymb}
\usepackage{mathtools}
\usepackage{bm}
\usepackage{dsfont}
\usepackage{newtxtext}
\usepackage{newtxmath}
\usepackage{graphicx}
\usepackage{booktabs}
\usepackage{siunitx}
\usepackage{xcolor}
\usepackage[hidelinks]{hyperref}
\usepackage[font=small]{caption}

\definecolor{ours}{HTML}{009A98}
\definecolor{reference}{HTML}{398739}
\definecolor{baseline}{HTML}{1F77B4}
\definecolor{annotation}{HTML}{8C877D}
\definecolor{footA}{HTML}{1F77B4}
\definecolor{footB}{HTML}{FF7F0E}
\definecolor{footC}{HTML}{2CA02C}
\definecolor{footD}{HTML}{D62728}
\definecolor{kinematicText}{HTML}{325CAE}
\definecolor{physicsText}{HTML}{C2AB2A}
\definecolor{dataText}{HTML}{009A98}
\definecolor{phaseText}{HTML}{5FAC35}

\makeatletter
\def\@IEEEsectpunct{\ \,}
\makeatother

\newcommand{\figref}[1]{Fig.~\ref{#1}}
\newcommand{\secref}[1]{Section~\ref{#1}}
\newcommand{\eqnref}[1]{\eqref{#1}}
\newcommand{\tabref}[1]{Table~\ref{#1}}
\newcommand{\OURMETHOD}{StyleWarp}

\begin{document}
\bstctlcite{IEEEexample:BSTcontrol}
\title{\LARGE \bf StyleWarp: Phase-Aligned Gait Models for Stylized, Velocity-Controllable Robot Locomotion}

% Author switch (see \anonymoustrue/\anonymousfalse near the top of the preamble).
\ifanonymous
  \author{Anonymous Authors}
\else
  \author{David M\"uller, Sammy Christen, Dario Mylonopoulos, Moritz B\"acher%
  \thanks{The authors are with Disney Research Imagineering.}%
  }
\fi

\maketitle
% As in the ieeeconf sample; remove both lines for the final RA-L version.
\thispagestyle{empty}
\pagestyle{empty}

\begin{abstract}
Robotic characters require believable, stylized locomotion under precise velocity control. Their style is usually defined by animators, who can typically author only a few gait cycles per character, and these often differ in period, phase, and contact timing. Existing approaches struggle in this sparse setting: motion blending degrades when clips are misaligned, procedural gait generators are tailored to specific morphologies, and adversarial imitation learning suffers from style degradation under unseen velocity commands. We introduce \OURMETHOD, a two-stage framework that achieves fine-grained velocity control across diverse robot morphologies while preserving artistic style. First, an encoder-decoder gait model, trained jointly with a learned phase warp, aligns a sparse set of gait cycles and their contact timings to synthesize kinematic references across continuous velocity commands. Second, a reinforcement learning (RL) policy conditioned on the model's latent code learns to track these references in simulation. In simulated experiments with three morphologically diverse robots, our method produces more plausible references and more accurate velocity tracking than motion blending and adversarial imitation learning. We then demonstrate the resulting policies on all three robots in the real world. Finally, we show that our method enables stylized, velocity-controllable locomotion on a simulated humanoid from only a few gait cycles of the 100STYLE dataset.
\end{abstract}

% RA-L wants keywords under the abstract only in the final version; for the initial submission they are
% selected in PaperPlaza (2 to 5, the first two from the RA-L keyword list).
% \begin{IEEEkeywords}
% Reinforcement Learning; Legged Robots; Art and Entertainment Robotics (RA-L list), plus two more keywords from the list
% \end{IEEEkeywords}

%%%%%%%%%%%%%%%%%%%%%%%%%%%%%%%%%%%%%%%%%%%%%%%%%%%%%%%%%%%%%%%%%%%%%%%%%%%%%%%%
\section{Introduction}
\label{sec:introduction}

Recent advances have enabled legged robots to learn stylized motion from reference data \cite{li2023learning, grandia2024design, aurand2026walk}. These capabilities are important for companion and entertainment robots such as BDX~\cite{grandia2024design}, Olaf~\cite{muller2026olaf}, and Cosmo~\cite{alvarez2025learning}, for which preserving a distinct locomotion style is essential to creating believable characters. Beyond preserving their characteristic motion, these robots must support precise tracking of velocity commands across a continuous space of forward, lateral, and turning velocities to enable responsive teleoperation and autonomous navigation. For humanoid robots, both can be achieved by training on large-scale human motion capture datasets using diffusion models and reinforcement learning (RL) \cite{aurand2026walk,luo2026sonic,zhao2026autoregressive}. However, for robotic characters with diverse morphologies and distinctive motion styles, reference gaits often need to be hand-authored by animators. Generating responsive, stylized locomotion across the full command space from only a sparse set of animator-authored examples remains challenging. Gaits for commands not covered by the available examples must be inferred while preserving the character's distinctive style. At the same time, the examples often differ in period, phase, and contact timing, making them difficult to combine without introducing artifacts such as inconsistent foot contacts.

\begin{figure}[t]
  \centering
  \includegraphics[width=\columnwidth]{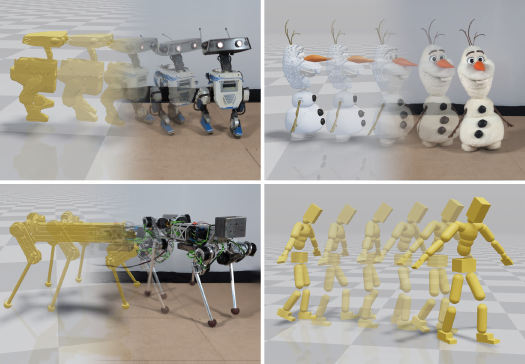}
  \caption{\textbf{Stylized, Velocity-Controllable Gaits.} Policies trained using \OURMETHOD\ from a sparse set of input gait cycles, demonstrated on BDX and a quadruped (left), and Olaf and a humanoid (right).}
  \label{fig:teaser}
\end{figure}

Existing work addresses this challenge either by generating kinematic references for an RL policy or by learning locomotion policies directly from demonstrations. Procedural gait generators reduce authoring effort by synthesizing motion references from a parameter space~\cite{han2026pmg,coros2011locomotion,hopkins2024interactive}, but this parameterization is often tailored to a specific morphology or gait family. Alternatively, dense gait libraries sample motion references across the command space and interpolate them to obtain references for desired velocities~\cite{grandia2024design,li2021reinforcement}. However, creating such libraries requires substantial authoring effort. Example-based motion blending instead interpolates directly between a small set of motion clips~\cite{feng2012analysis,kovar2004automated,rose1998verbs,park2002online}, but its quality degrades if the clips are not temporally aligned or differ in contact timing. Adversarial imitation learning, in contrast, encourages a policy to match the motion distribution of the demonstrations~\cite{peng2021amp,peng2022ase,tessler2023calm,boursin2024regail}, allowing it to produce behaviors beyond the demonstrations. However, balancing style and task rewards is challenging~\cite{alvarez2025learning}, and gaits produced for commands absent from the demonstrations often suffer from style degradation, as shown in the accompanying video.

We introduce \OURMETHOD, a two-stage framework for learning stylized, velocity-controllable locomotion from sparse gait cycles across diverse robot morphologies (\figref{fig:teaser}). In the first stage, we learn a kinematic gait model that blends sparse input cycles to generate periodic, command-conditioned references across the command space. Since the input cycles may differ in period, phase, contact timing, and motion features such as arm swings and head nods, a learned phase warp aligns them to a shared phase representation. An encoder-decoder conditioned on the desired command and learned phase then predicts reference poses, foot contacts, and phase rates. We train the model using reconstruction, regularization, and forward-kinematics losses to reproduce the input cycles at their commands, while encouraging smooth transitions and preserving their style across the command space. In the second stage, an RL policy conditioned on the model's latent code tracks these references.

In our evaluation, we compare the kinematic gait model with radial basis function (RBF) blending~\cite{rose1998verbs,park2002online}, with and without dynamic time warping (DTW) alignment. We compare the RL gait policy with ReGAIL~\cite{boursin2024regail}, an adversarial imitation learning method, and with a policy tracking RBF-blended references. We find that \OURMETHOD\ produces more plausible references and more accurate velocity tracking than these methods in simulation on three robots with diverse morphologies, namely BDX~\cite{grandia2024design}, Olaf~\cite{muller2026olaf}, and a custom quadruped. We also demonstrate our approach for these robots on real hardware. Finally, we apply our pipeline to five styles from the 100STYLE~\cite{mason2022real} dataset on a simulated humanoid.

Our contributions are:
\begin{itemize}
    \item A two-stage framework for stylized, velocity-controllable locomotion that turns a small set of gait cycles into continuous kinematic references tracked by an RL policy.
    \item A learned phase warp aligning gait cycles with different periods and contact timing, enabling smooth references across the command space while preserving motion features.
    \item An evaluation against motion blending and adversarial imitation learning on BDX, Olaf, a quadruped, and five 100STYLE styles on a simulated humanoid, including hardware deployment on the three robots.
\end{itemize}

%%%%%%%%%%%%%%%%%%%%%%%%%%%%%%%%%%%%%%%%%%%%%%%%%%%%%%%%%%%%%%%%%%%%%%%%%%%%%%%%
\section{Related Work}
\label{sec:related_work}

\paragraph{Stylized Motion Generation.} Stylized motion generation can be broadly categorized into procedural gait generation, example-based motion blending, and learned generative models. Procedural methods include parametric models of human walking~\cite{han2026pmg} and quadruped locomotion~\cite{coros2011locomotion}. However, these methods are typically constrained to specific gait styles and morphologies. Closest to our setting, an interactive tool for robotic characters~\cite{hopkins2024interactive} blends a small set of walk cycles across velocities, but these must be authored within the tool, and the approach is limited to bipedal walking.
%, where animators define motions within a parameter space and blend authored samples into whole-body references
%
Example-based methods aim to generate motion directly from example clips. Among these, interpolation-based approaches, such as barycentric interpolation~\cite{feng2012analysis} and blend spaces~\cite{kovar2004automated}, are restricted to the convex hull of the provided examples. Motion matching~\cite{holden2020learned,kang2021animal} requires a large motion dataset to cover the command space. In contrast, fitting a model to the examples, such as RBFs combined with a linear term~\cite{rose1998verbs,park2002online}, yields a continuous function over the command space that also extrapolates beyond the examples. However, these methods still blend clips frame by frame and therefore require the examples to be temporally aligned in period, phase, and contact timing.
Learned motion generators enable expressive, stylized motion synthesis using mixture-of-experts networks~\cite{zhang2018mode}, variational autoencoders~\cite{kang2025walk,wang2026motionbricks}, and diffusion models~\cite{tevet2023human,chen2024taming,serifi2024robot,aurand2026walk,zhao2026autoregressive}. However, they typically rely on large motion datasets such as 100STYLE~\cite{mason2022real}, which are costly to collect and rarely available for robotic characters with distinct, non-anthropomorphic shapes.
In contrast, \OURMETHOD\ learns a continuous, command-conditioned gait model from just a few gait cycles per character or style.

\paragraph{Temporal Alignment and Motion Phase.} Blending motion clips requires corresponding events, such as foot contacts or characteristic arm swings, to be temporally aligned. Temporal alignment methods establish these correspondences through manually designed time warps~\cite{witkin1995motion} or automatic techniques such as DTW~\cite{bruderlin1995motion}, later extended to register multiple clips against a common reference while matching foot contacts~\cite{kovar2003flexible}. Phase representations provide a complementary approach by assigning each frame a cyclic temporal coordinate. Periodic motion has been represented using Fourier bases~\cite{unuma1995fourier}, phases derived from foot contacts~\cite{holden2017phase,starke2020local,mason2022real}, and learned phase manifolds~\cite{starke2022deepphase,li2024fld}, including representations shared across different morphologies~\cite{li2024walkthedog}. Unlike methods that align clips to a reference or infer phase independently from each motion, \OURMETHOD\ jointly learns a phase warp per input cycle and a command-conditioned gait model, encouraging consistent correspondences across the command space through smoothness regularization.

\paragraph{Reinforcement Learning for Stylized Locomotion.} RL enables physics-based characters and robots to imitate motion clips~\cite{peng2018deepmimic,won2020scalable,luo2023perpetual,serifi2024vmp,peng2020learning}. For velocity-controllable, stylized locomotion, policies either track kinematic references parameterized by velocity commands~\cite{li2021reinforcement,grandia2024design,muller2026olaf} or combine command-tracking rewards with adversarial style rewards, both for physically simulated characters~\cite{peng2021amp,peng2022ase,tessler2023calm} and robots~\cite{escontrela2022adversarial,wu2023learning,li2023learning,alvarez2025learning}. To learn a command-conditioned quadruped policy, OmniMimic~\cite{wu2026omnimimic} distills tracking policies trained per demonstration into a single policy. Most similar to our approach, ReGAIL~\cite{boursin2024regail} learns velocity-controllable, stylized locomotion from a single demonstration through adversarial imitation learning.
However, its gait style at commands absent from the demonstration is not explicitly constrained and degrades, as shown in the accompanying video. In contrast, \OURMETHOD\ tracks references from a continuous, command-conditioned kinematic gait model that explicitly constrains the motion style at every command.
%and applies to diverse robot morphologies.

%%%%%%%%%%%%%%%%%%%%%%%%%%%%%%%%%%%%%%%%%%%%%%%%%%%%%%%%%%%%%%%%%%%%%%%%%%%%%%%%
\section{Overview}
\label{sec:overview}
\begin{figure}[t]
  \centering
  \includegraphics[width=\columnwidth]{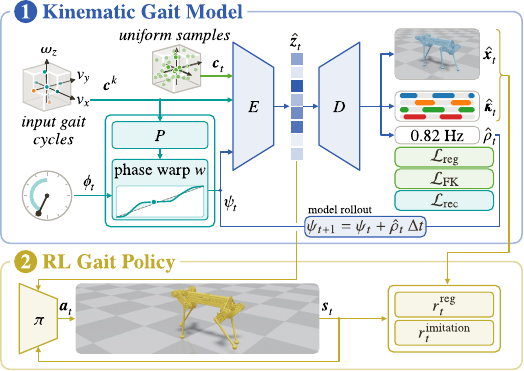}
  \caption{\textbf{Method Overview.} We train the \textcolor{kinematicText}{kinematic gait model} on sparse gait cycles. The phase network $P$ predicts a warp $w$ from raw phase $\phi_t$ to learned phase $\psi_t$. The encoder $E$ and decoder $D$ map the command and learned phase through the latent code $\hat{\mathbf{z}}_t$ to the reference pose $\hat{\mathbf{x}}_t$, foot contacts $\hat{\bm{\kappa}}_t$, and phase rate $\hat\rho_t$. We evaluate the \textcolor{dataText}{reconstruction loss $\mathcal{L}_{\text{rec}}$} at the input gait cycles' commands and raw phases, and the \textcolor{phaseText}{regularization loss $\mathcal{L}_{\text{reg}}$ and FK loss $\mathcal{L}_{\text{FK}}$} at uniformly sampled commands and learned phases. We then train the \textcolor{physicsText}{RL gait policy} $\pi$ in simulation, conditioned on the robot state $\mathbf{s}_t$ and latent code $\hat{\mathbf{z}}_t$, to track the generated references using the imitation reward $r_t^{\text{imitation}}$ and the regularization reward $r_t^{\text{reg}}$. During policy rollouts, the predicted phase rate $\hat\rho_t$ advances the learned phase.}
  \label{fig:architecture}
\end{figure}

Our goal is to learn a velocity-controllable locomotion policy for commands
$\mathbf{c}_t = (v_{x,t}, v_{y,t}, \omega_{z,t}) \in \mathbb{R}^3$, specifying forward, lateral, and turning velocities, throughout the axis-aligned command space spanned by sparse input gait cycles. For example, the inputs may comprise a single cycle per forward, lateral, and turning motion, or unstructured, stylized cycles extracted from a larger motion dataset.

To achieve this goal, \OURMETHOD\ consists of two stages (\figref{fig:architecture}). First, we train a kinematic gait model (\secref{sec:kinematic_model}) on the input gait cycles to generate periodic, command-conditioned references. Since the input cycles may differ in period, phase, contact timing, and characteristic motion features, we learn a phase warp that maps each of them to a shared phase representation. An encoder-decoder then maps the learned phase and desired command to a latent code and decodes the reference pose, foot contacts, and phase rate. We train the phase warp and encoder-decoder jointly using reconstruction, regularization, and forward-kinematics (FK) losses, so the shared phase representation emerges without direct supervision. Second, we freeze the kinematic gait model and generate references from uniformly sampled commands. An RL gait policy $\pi$ (\secref{sec:rl}), conditioned on the latent code $\hat{\mathbf{z}}_t$ and robot state $\mathbf{s}_t$, learns in simulation to track these references using the imitation reward $r_t^{\text{imitation}}$ and regularization reward $r_t^{\text{reg}}$, while the predicted phase rate $\hat\rho_t$ advances the learned phase.

%%%%%%%%%%%%%%%%%%%%%%%%%%%%%%%%%%%%%%%%%%%%%%%%%%%%%%%%%%%%%%%%%%%%%%%%%%%%%%%%
\section{Kinematic Gait Model}
\label{sec:kinematic_model}

The kinematic gait model (\figref{fig:architecture}, top) generates periodic references conditioned on a command $\mathbf{c}_t$ and learned phase $\psi_t$. The encoder $E$ maps the command and the sine-cosine embedding of the learned phase to a latent code
\begin{equation}
\hat{\mathbf{z}}_t
= \tanh \big( E\big(\sin 2\pi\psi_t,\cos 2\pi\psi_t,\mathbf{c}_t\big)\big).
\end{equation}
The decoder $D$ uses this code to predict a reference pose $\hat{\mathbf{x}}_t$, foot-contact probabilities $\hat{\bm{\kappa}}_t$, and the learned-phase rate $\hat\rho_t$
\begin{equation}
\big(\hat{\mathbf{x}}_t,\hat{\bm{\kappa}}_t,\hat\rho_t\big)
= D(\hat{\mathbf{z}}_t).
\end{equation}

\begin{figure}[t!]
  \centering
  \includegraphics[width=\columnwidth]{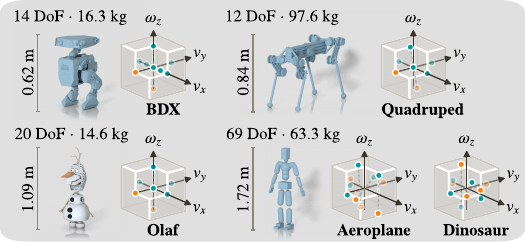}
  \caption{\textbf{Input Gait Cycles.} Animator-authored or extracted cycles are marked in \textcolor{ours}{teal},
    their mirrored counterparts in \textcolor{footB}{orange}. For the humanoid, two of the five 100STYLE~\cite{mason2022real} styles are shown.}
  \label{fig:command_samples}
\end{figure}
\begin{table}[tb]
    \centering
    \caption{\textbf{Kinematic Gait Model Losses.} Hats ($\hat{\cdot}$) denote quantities generated by the kinematic gait model, and superscript $k$ denotes input gait cycle $k$. $\mathcal S_c$ and $\mathcal S_a$ denote the command smoothness and anchor penalty, respectively. $\boxminus$ denotes the $\mathrm{SO}(3)$ log-map difference. The mean phase rate of the input gait cycles is denoted by $\bar\rho$, $\operatorname{sg}$ denotes stop-gradient, and $\operatorname{BCE}$ denotes binary cross-entropy loss.}
    \label{tab:kinematic_losses}
    \footnotesize
    \begin{tabular}{l | l | r}\toprule
    \textbf{Name} & \textbf{Loss Term} & \textbf{Weight} \\
    \midrule
    \multicolumn{3}{c}{\textit{Reconstruction}} \\
    \midrule
    Joint position & $\lVert\hat{\mathbf{q}}_t-\mathbf{q}_t^k\rVert^2$ & $1.0$ \\
    Root translation & $\lVert\hat{\mathbf{p}}_t-\mathbf{p}_t^{k}\rVert^2$ & $10.0$ \\
    Root orientation & $\lVert\hat{\mathbf{R}}_t\boxminus\mathbf{R}_t^{k}\rVert^2$ & $1.0$ \\
    Contacts & $\operatorname{BCE}(\hat{\bm{\kappa}}_t,\bm{\kappa}_t^k)$ & $1.0$ \\
    Phase rate & $(\hat\rho_t-\operatorname{sg}(\dot\psi_t^k))^2$ & $5.0$ \\
    \midrule
    \multicolumn{3}{c}{\textit{Regularization}} \\
    \midrule
    Command & $\mathcal S_c(\hat{\mathbf{q}}_t)+10\mathcal S_c(\hat{\mathbf{p}}_t)+\mathcal S_c(\hat{\mathbf{R}}_t)$ & $2.5$ \\
    & $\quad+\mathcal S_c(\hat{\bm{\kappa}}_t)+\mathcal S_c(\hat\rho_t)$ & \\
    Anchor & $\mathcal S_a(\hat{\mathbf{q}}_t)+10\mathcal S_a(\hat{\mathbf{p}}_t)+\mathcal S_a(\hat{\mathbf{R}}_t)$ & $0.25$ \\
    & $\quad+\mathcal S_a(\hat{\bm{\kappa}}_t)+\mathcal S_a(\hat\rho_t)$ & \\
    Phase-rate prior & $(\hat\rho_t-\bar\rho)^2$ & $0.025$ \\
    \midrule
    \multicolumn{3}{c}{\textit{Forward Kinematics}} \\
    \midrule
    Foot height & $\sum_{f}\operatorname{sg}(\hat\kappa_{f,t})\big(\hat p^{\text{sole}}_{f,z,t}\big)^2$ & $10.0$ \\
    \bottomrule
    \end{tabular}
\end{table}

\subsection{Input Gait Cycles}
\label{sec:gait_data}
For each robot and motion style, \OURMETHOD\ takes $K$ input gait cycles, either authored by an animator or extracted from motion datasets (\figref{fig:command_samples}). Each cycle $k$ has a period $T^k$ and a constant input command $\mathbf{c}^k=(v_x^k,v_y^k,\omega_z^k)$. We extract the command such that integrating it over one cycle reproduces the robot's change in horizontal position and heading. Integrating this command from the initial position and heading defines a reference trajectory, which we use to establish the path frame~\cite{grandia2024design}. 
All quantities in the kinematic gait model related to the root pose are expressed in this path frame.

Each input gait cycle is represented by its pose $\mathbf{x}_t^k=(\mathbf{p}_t^{k},\mathbf{R}_t^{k},\mathbf{q}_t^k)$ and foot-contact labels $\bm{\kappa}_t^k\in\{0,1\}^F$ for $t\in[0,T^k)$. Here, $\mathbf{p}_t^{k}\in\mathbb{R}^3$ and $\mathbf{R}_t^{k}\in\mathrm{SO}(3)$ denote the root position and orientation in the path frame, $\mathbf{q}_t^k\in\mathbb{R}^J$ denotes the $J$ joint positions, and $\bm{\kappa}_t^k$ marks the contact state of the $F$ feet. We detect these contacts from foot height using the threshold specified in \secref{sec:implementation_details}. The gait model predicts poses $\hat{\mathbf{x}}_t=(\hat{\mathbf{p}}_t,\hat{\mathbf{R}}_t,\hat{\mathbf{q}}_t)$ in the same representation, together with contact probabilities $\hat{\bm{\kappa}}_t\in[0,1]^F$.

\subsection{Learned Phase Alignment}
\label{sec:learned_phase}
Learning a smooth, phase-conditioned gait model from sparse input cycles requires aligning them. Phase variables are used to represent the motion state within each gait cycle~\cite{holden2017phase,starke2020local,starke2022deepphase,li2024walkthedog}. However, a raw phase defined independently per cycle $k$, $\phi_t^k=t/T^k$, can correspond to different motion states across cycles, resulting in inconsistent references, as shown in \secref{sec:results_kinematic}. To address this, we learn a phase warp $w(P(\mathbf{c}^k),\phi_t^k)$ that maps the raw phase $\phi_t^k$ of gait cycle $k$ and the command $\mathbf{c}^k$, after passing through the phase network $P$, to a shared learned phase $\psi_t^k$. The warp must be smooth and strictly monotonic, $\partial w/\partial\phi_t^k>0$, to preserve frame order, while satisfying $w(P(\mathbf{c}^k),\phi_t^k+1)=w(P(\mathbf{c}^k),\phi_t^k)+1$ so each input cycle maps to one learned cycle.

To ensure smoothness and cycle closure by construction, we parameterize the phase warp using an offset $o^k \in \mathbb{R}$ and a finite Fourier series with $H$ harmonics and coefficients ${\bm{\alpha}}^k,{\bm{\beta}}^k \in \mathbb{R}^H$. The phase network $P$ predicts the offset and coefficients from the command $\mathbf{c}^k$ of each gait cycle, resulting in a warp
\begin{equation}
  \psi_t^k = \phi_t^k + o^k + \sum_{h=1}^{H}
    \big(\alpha_h^k\sin(2\pi h\phi_t^k)+\beta_h^k\cos(2\pi h\phi_t^k)\big).
  \label{eq:warp}
\end{equation}
We normalize the Fourier coefficients to ensure that the learned phase is strictly increasing. Differentiating \eqnref{eq:warp} and applying $|\sin(\cdot)|,|\cos(\cdot)|\leq 1$ yields the lower bound
\begin{equation}
  \frac{\partial\psi_t^k}{\partial\phi_t^k}
  \geq 1-2\pi\sum_{h=1}^{H}h\big(|\alpha_h^k|+|\beta_h^k|\big).
\end{equation}
To keep this bound above a margin  $m\in[0,1)$, $P$ outputs raw coefficients $\tilde{\bm{\alpha}}^k,\tilde{\bm{\beta}}^k$, which we scale by
\begin{equation}
  s^k =
  \frac{1-m}{
    1+2\pi\sum_{h=1}^{H}h\big(
      |\tilde{\alpha}_h^k|+|\tilde{\beta}_h^k|
    \big)
  },
\end{equation}
yielding $\bm{\alpha}^k=s^k\tilde{\bm{\alpha}}^k$ and $\bm{\beta}^k=s^k\tilde{\bm{\beta}}^k$.

During RL training (\secref{sec:rl}), no raw phase is available, so we advance the learned phase $\psi_t$ directly and therefore train the gait model to predict its phase rate $\hat\rho_t$. For each input gait cycle $k$, the chain rule gives the target rate
\begin{equation}
  \dot\psi_t^k
  = \frac{\partial\phi_t^k}{\partial t}
    \frac{\partial w(P(\mathbf{c}^k),\phi_t^k)}{\partial\phi_t^k}
  = \frac{1}{T^k}\frac{\partial w(P(\mathbf{c}^k),\phi_t^k)}{\partial\phi_t^k}.
  \label{eq:rate_target}
\end{equation}

\subsection{Training Procedure}
\label{sec:losses}
\label{sec:training_objective}

We train the gait model using three loss terms (\tabref{tab:kinematic_losses}). The reconstruction loss $\mathcal{L}_{\text{rec}}$ anchors predictions to the input gait cycles, the regularization loss $\mathcal{L}_{\text{reg}}$ encourages smooth variation across commands, and the FK loss $\mathcal{L}_{\text{FK}}$ encourages consistency between predicted contact probabilities and foot heights. We evaluate these objectives using two batches of $1024$ samples per iteration (\figref{fig:architecture}). We evaluate $\mathcal{L}_{\text{rec}}$ on the input gait cycles at raw phases $\phi_t^k\sim\mathcal{U}[0,1)$, and $\mathcal{L}_{\text{reg}}$ and $\mathcal{L}_{\text{FK}}$ at commands $\mathbf{c}_t$ uniform over the command space and learned phases $\psi_t\sim\mathcal{U}[0,1)$.

\paragraph{Reconstruction Loss.}

The reconstruction loss $\mathcal{L}_{\text{rec}}$ anchors the model predictions to the corresponding quantities of the sampled input gait cycle $k$. It combines squared Euclidean losses on joint positions $\hat{\mathbf{q}}_t$ and root translation $\hat{\mathbf{p}}_t$, a squared $\mathrm{SO}(3)$ log-map loss on root orientation $\hat{\mathbf{R}}_t$, and a binary cross-entropy loss on foot-contact probabilities $\hat{\bm{\kappa}}_t$. The predicted phase rate $\hat\rho_t$ is supervised against the target rate $\dot\psi_t^k$ from \eqnref{eq:rate_target} using a squared loss. While this term supervises the predicted phase rate, the regularization losses introduced below drive consistent phase alignments across input gait cycles. To keep these objectives decoupled, we apply stop-gradient to the target rate, $\operatorname{sg}(\dot\psi_t^k)$, so this loss does not propagate gradients into the learned phase.
%, preventing the phase network from adapting its alignment to minimize the rate loss.

\paragraph{Regularization Losses.}

We regularize the gait model to produce smooth references across commands. These losses act on the learned phase, encouraging corresponding poses and contact events to align at consistent learned phases without directly affecting the phase warp. The reconstruction loss introduced above simultaneously trains the warp to map input cycles into this shared phase representation.

To encourage smooth variation across the command space, we penalize second-order finite differences $\mathcal S_c$ of the model outputs along a random unit direction $\mathbf{u}_t$, sampled uniformly for each sampled command $\mathbf{c}_t$, using step size $\delta$ at a fixed learned phase $\psi_t$. Let $\hat y\in\{\hat{\mathbf{q}}_t,\hat{\mathbf{p}}_t,\hat{\mathbf{R}}_t, \hat{\bm{\kappa}}_t,\hat\rho_t\}$ denote a generic model output. The penalty is
\begin{equation}
  \mathcal S_c(\hat y) = \left\lVert\hat y(\mathbf{c}_t+\delta\mathbf{u}_t) - 2\hat y(\mathbf{c}_t) + \hat y(\mathbf{c}_t-\delta\mathbf{u}_t) \right\rVert^2,
  \label{eq:command_d2}
\end{equation}
where rotational differences are computed using the $\mathrm{SO}(3)$ log map. 
With only the reconstruction and command smoothness losses, however, the model fits the input gait cycles only at their respective commands and collapses to a single averaged gait across the rest of the command space, as shown in \secref{sec:ablations}. We therefore introduce an anchor penalty $\mathcal S_a$ on the second-order difference between the sampled command $\mathbf{c}_t$, each input command $\mathbf{c}^k$, and their midpoint, which encourages outputs to vary approximately linearly away from each input cycle,
\begin{equation}
  \mathcal S_a(\hat y)
  = \sum_{k=1}^{K} g_t^k \left\lVert
    \hat y(\mathbf{c}^k)
    -2\hat y\left(\frac{\mathbf{c}^k+\mathbf{c}_t}{2}\right)
    +\hat y(\mathbf{c}_t)
  \right\rVert^2,
  \label{eq:anchor_d2}
\end{equation}
where the weight
\begin{equation*}
  g_t^k=\exp\left(-\frac{\lVert\mathbf{c}_t-\mathbf{c}^k\rVert^2}{2\sigma^2}\right)
\end{equation*}
emphasizes input commands close to the sampled command.

Finally, we regularize the decoded phase rate toward the mean phase rate $\bar\rho = \frac{1}{K} \sum_{k=1}^K \frac{1}{T^k}$ across all input gait cycles, discouraging slow, fast, or negative phase progression.

\paragraph{Forward-Kinematics Loss.}
To align predicted foot contacts with the decoded motion, we introduce a forward-kinematics loss that penalizes sole height during predicted contact phases. For each foot $f$, we compute the height $\hat p^{\text{sole}}_{f,z}$ of its lowest point from the decoded pose using FK and penalize its squared value, weighted by the predicted contact probability. We apply stop-gradient to the contact prediction so that the loss cannot be reduced by predicting fewer contacts. This drives stance feet to the ground at zero height while leaving swing trajectories unconstrained.

%%%%%%%%%%%%%%%%%%%%%%%%%%%%%%%%%%%%%%%%%%%%%%%%%%%%%%%%%%%%%%%%%%%%%%%%%%%%%%%%
\section{RL Gait Policy}
\label{sec:rl}
\begin{table}[tb]
    \centering
    \caption{\textbf{Reward Terms.} Hats ($\hat{\cdot}$) denote quantities generated by the kinematic gait model. $J^{\mathrm{U}}$ and $J^{\mathrm{L}}$ denote the numbers of upper- and lower-body joints. $\boxminus$ denotes the $\mathrm{SO}(3)$ log-map difference, $\mathds{1}$ the indicator function, and $\lfloor\cdot\rceil$ rounding to the nearest integer.}
    \label{tab:rewards}
    \footnotesize
    \begin{tabular}{l | l | r}\toprule
    \textbf{Name} & \textbf{Reward Term} & \textbf{Weight} \\
    \midrule
    \multicolumn{3}{c}{\textit{Imitation}} \\
    \midrule
    Survival & $1.0$ & $1.0$ \\
    Root position & $\exp\left(-\lVert\mathbf{p}_t-\hat{\mathbf{p}}_t\rVert^2/0.045\right)$ & $0.3$ \\
    Root orientation & $\exp\left(-\lVert\mathbf{R}_t\boxminus\hat{\mathbf{R}}_t\rVert^2/0.06125\right)$ & $0.5$ \\
    Upper joint position & $-\lVert\mathbf{q}_t^{\mathrm{U}}-\hat{\mathbf{q}}_t^{\mathrm{U}}\rVert^2$ & $6.25/J^{\mathrm{U}}$ \\
    Lower joint position & $-\lVert\mathbf{q}_t^{\mathrm{L}}-\hat{\mathbf{q}}_t^{\mathrm{L}}\rVert^2$ & $1.25/J^{\mathrm{L}}$ \\
    Contact & $\sum_{f} \mathds{1}[\kappa_{f,t} = \lfloor \hat\kappa_{f,t} \rceil]$ & $0.025$ \\
    \midrule
    \multicolumn{3}{c}{\textit{Regularization}} \\
    \midrule
    Action rate & $-\lVert \mathbf{a}_t - \mathbf{a}_{t-1} \rVert^2$ & $5.0 \cdot 10^{-4}$ \\
    Joint acceleration & $-\sum_j \ddot q_{j,t}^2$ & $5.0 \cdot 10^{-9}$ \\
    Impact reduction~\cite{muller2026olaf} & $-\sum_f\Delta v_{f,z,t}^2$ & $2.5 \cdot 10^{-3}$ \\
    \bottomrule
    \end{tabular}
\end{table}

Building on previous work in character control~\cite{grandia2024design,muller2026olaf}, we formulate gait tracking as an RL problem, training a policy in simulation to track the command-conditioned references generated by our kinematic gait model. During policy training, we freeze the encoder $E$ and the decoder $D$ networks. At each control step, the encoder maps the current learned phase $\psi_t$ and the uniformly sampled command $\mathbf{c}_t$ to the latent code $\hat{\mathbf{z}}_t$. The policy then maps $\hat{\mathbf{z}}_t$ and the robot state $\mathbf{s}_t$ to an action $\mathbf{a}_t\sim\pi_\theta(\cdot\mid\hat{\mathbf{z}}_t,\mathbf{s}_t)$, which specifies joint-position targets tracked by low-level proportional-derivative (PD) controllers. After each control step, we compute a reward $r_t=r(\mathbf{s}_t,\mathbf{a}_t,\mathbf{s}_{t+1},\hat{\mathbf{x}}_t,\hat{\bm{\kappa}}_t)$ that encourages reference tracking and robust balance. 

The robot state $\mathbf{s}_t$ comprises the root pose relative to the path frame (\secref{sec:gait_data}), root velocities in the root frame, joint positions and velocities, and the last two actions
\begin{equation}
    \mathbf{s}_t \coloneq
    \big(
        \mathbf{p}_t,\mathbf{R}_t,
        \mathbf{v}_t,\bm{\omega}_t,
        \mathbf{q}_t,\dot{\mathbf{q}}_t,
        \mathbf{a}_{t-2:t-1}
    \big).
    \label{eq:observations}
\end{equation}
During policy rollouts, the path frame advances by integrating the commanded forward, lateral, and turning velocities, while the learned phase advances at the predicted phase rate, $\psi_{t+1}=\psi_t+\hat\rho_t\,\Delta t$, where $\Delta t$ is the control timestep at \SI{50}{\hertz}.

We train the policy using imitation $r_t^{\mathrm{imitation}}$ and regularization $r_t^{\mathrm{reg}}$ rewards (\tabref{tab:rewards}). The imitation reward promotes tracking of the reference root pose, joint positions, and foot contacts. We obtain binary reference contacts by thresholding predicted contact probabilities and compare them with the simulated contact state $\kappa_{f,t}$ of each foot $f$. The regularization reward penalizes action rates, joint accelerations, and changes in vertical foot velocity $\Delta v_{f,z,t}$ between steps, the latter to reduce footstep noise~\cite{muller2026olaf}.

%%%%%%%%%%%%%%%%%%%%%%%%%%%%%%%%%%%%%%%%%%%%%%%%%%%%%%%%%%%%%%%%%%%%%%%%%%%%%%%%
\section{Results}
\label{sec:results}

\subsection{Implementation Details}
\label{sec:implementation_details}

\paragraph{Data curation.}
We train the kinematic gait model on animator-authored data for BDX, Olaf, and the quadruped, and motion-captured data for the SMPL~\cite{loper2015smpl} humanoid. We define foot contact as the lowest point of the foot being within $\SI{1}{\centi\meter}$ of the floor. \figref{fig:command_samples} illustrates the four embodiments, their mass, height, and degrees of freedom (DoF), together with the input gait cycles and their associated commands.

For Olaf and the quadruped, the animator-authored data comprise five gait cycles: in-place, forward, backward, lateral, and turning. Mirroring the lateral and turning cycles across the sagittal plane yields seven input cycles each. The BDX dataset~\cite{grandia2024design} additionally includes forward and backward cycles at an intermediate speed, resulting in nine input cycles.

To showcase our method on a wider range of motion styles, with noisier contacts, imperfect loop closure, and more diverse motions, we apply it to five 100STYLE styles on the SMPL humanoid: Penguin, March, Chicken, Dinosaur, and Aeroplane. We define a gait cycle from one left-foot touchdown to the next and select one cycle for each of four command directions (forward, backward, lateral, and turning). The command component along the respective direction reaches at least   $75\%$ of its maximum for the selected cycles. Commands may also contain components along other directions. Among eligible cycles, we choose the one with the smallest mismatch between the first and last frames, measured by mean joint position error, root height difference, and root orientation difference. We select one slow cycle near the center of the command range. Mirroring the five selected cycles yields ten input cycles per style.

\paragraph{Kinematic gait model.}
The phase, encoder, and decoder networks are multilayer perceptrons (MLPs) with three hidden layers of $256$ units and exponential linear unit (ELU) activations. The latent dimension is $32$, and the phase warp uses $H=8$ Fourier harmonics with a slope margin of $m=0.5$. With each command axis normalized to $[-1,1]$, we set the finite-difference step to $\delta=0.15$ and the anchor length scale to $\sigma=0.3$. We train the model for $100\,000$ steps using Adam, with a cosine decay from $5\mathbin{\cdot}10^{-4}$ to $5\mathbin{\cdot}10^{-6}$. Training takes approximately $\SI{30}{\minute}$ on a single RTX 5090.

\paragraph{RL training.}
For each robot and motion style, we train a separate policy using proximal policy optimization (PPO)~\cite{schulman2017proximal}. The actor and critic are MLPs with three hidden layers of 512 units and ELU activations. Commanded velocities are sampled uniformly from the command space and resampled every $\SI{2.5}{\second}$. To bridge the sim-to-real gap, we randomize body masses by $\pm10\%$, joint armatures by $\pm20\%$, and static and dynamic friction coefficients uniformly between $0.4$ and $0.8$. We additionally perturb the initial root and joint states and apply periodic random velocity pushes of up to $\SI{0.25}{\meter\per\second}$. We use an asymmetric critic that additionally observes the randomized physical parameters. Episodes terminate if the root height falls below $\SI{0.15}{\meter}$ or after $\SI{10}{\second}$. We train using $4096$ parallel environments for $20\,000$ iterations. In our experiments, training takes approximately $\SI{5}{\hour}$ on a single RTX 5090.

\subsection{Metrics}
\label{sec:metrics}
We evaluate the kinematic gait model on reconstruction, kinematic plausibility, and command-space consistency, and the gait policy on reconstruction, command tracking, and contact consistency (\tabref{tab:metrics}).

Unless stated otherwise, we evaluate a grid of $20$ commands per axis, spanning each task's command space (\figref{fig:command_samples}), at $50$ phases per cycle, and average over all robots and styles. Since the compared methods use raw, DTW-aligned, or learned phases and policy rollouts have no phase, we align all compared cycles at the first touchdown of the left foot, or the left front foot for the quadruped. We train all models and policies with three random seeds and report the mean and standard deviation over all evaluation samples of all seeds.

\begin{table}[tb]
    \centering
    \caption{\textbf{Evaluation Metrics.}}
    \label{tab:metrics}
    \footnotesize
    \begin{tabular}{l | l | l}\toprule
    \textbf{Name} & \textbf{Description} & \textbf{Unit} \\
    \midrule
    \multicolumn{3}{c}{\textit{Reconstruction}} \\
    \midrule
    MPJAE & Mean per-joint angle error & \si{\degree} \\
    RPE & Root position error & \si{\milli\meter} \\
    ROE & Geodesic root orientation error & \si{\degree} \\
    CA & Foot contact accuracy & \si{\percent} \\
    PRE & Mean absolute phase-rate error & \si{\milli\hertz} \\
    \midrule
    \multicolumn{3}{c}{\textit{Kinematic Plausibility}} \\
    \midrule
    GP & Mean ground penetration depth & \si{\milli\meter} \\
    FS & Mean foot skating speed during contact & \si{\centi\meter\per\second} \\
    \midrule
    \multicolumn{3}{c}{\textit{Command-Space Consistency}} \\
    \midrule
    CC & Contact consistency & \si{\percent} \\
    AE & Anchor error, MPJAE to nearby input cycles & \si{\degree} \\
    JC & Joint curvature across commands & \si{\degree} \\
    \midrule
    \multicolumn{3}{c}{\textit{Command Tracking}} \\
    \midrule
    LVE & Linear velocity error & \si{\centi\meter\per\second} \\
    TVE & Turning velocity error & \si{\degree\per\second} \\
    \bottomrule
    \end{tabular}
\end{table}

\textbf{Reconstruction.} We measure how accurately the cycle generated at each input command $\mathbf{c}^k$ reproduces the input cycle. MPJAE, RPE, and ROE quantify the errors in joint angles, root position, and root orientation. CA is the percentage of frames with correct foot contacts, and PRE is the phase-rate error.

\textbf{Kinematic plausibility.} We compute the lowest point of each foot using FK. GP is the mean depth below the ground across all frames, and FS the mean horizontal speed of this point relative to the ground during predicted contact phases.

\textbf{Command tracking.} We average each policy's velocity over \SI{10}{\second} at every grid command. LVE is the planar velocity error norm, TVE the absolute turning velocity error.

\textbf{Command-space consistency.} We evaluate how consistently the generated references vary across the command grid. CC is the percentage of foot contact states that agree with the majority state at the same phase. The anchor error (AE) is the MPJAE between each input cycle and the generated cycles at grid commands within \SI{20}{\percent} of the command range from its command. The joint curvature (JC), reported only in the ablation, is the mean absolute second-order difference of joint positions along each command axis, with step size $\delta$.

\subsection{Kinematic Gait Model}
\label{sec:results_kinematic}

We compare the kinematic gait model against RBF blending on raw phases (RBF+Raw)~\cite{rose1998verbs,park2002online}, which combines RBFs with a linear fit to generate references across the command space. We add a variant with DTW (RBF+DTW)~\cite{kovar2003flexible}, which aligns joint trajectories and foot contacts across input cycles to account for temporal differences before blending, using the input cycle whose command is closest to zero as the reference.

\tabref{tab:results} compares the generated references across the command space. \OURMETHOD\ outperforms both blending baselines on all metrics except AE. Unlike the baselines, \OURMETHOD\ supports incorporating additional differentiable objectives on its outputs during training, allowing us to explicitly optimize properties such as kinematic plausibility. For example, the FK loss penalizes foot penetration, reducing GP by an order of magnitude compared to both baselines. In addition, \OURMETHOD\ produces more consistent contacts and less foot skating than either baseline. RBF blending achieves slightly lower AE, as its outputs are weighted sums of the input cycles, dominated near each input command by that cycle.
\begin{table}[t]
    \centering
    \caption{\textbf{Kinematic Gait Model Comparison.} We compare \OURMETHOD\ with RBF blending using raw and DTW-aligned phases. Results are reported as mean $\pm$ standard deviation.}
    \label{tab:results}
    \footnotesize
    \setlength{\tabcolsep}{0pt}
    \begin{tabular*}{\columnwidth}{@{\extracolsep{\fill}} l cc cc @{}}
        \toprule
        & \multicolumn{2}{c}{\textit{Kinematic Plausibility}} & \multicolumn{2}{c}{\textit{Command-Space Consistency}} \\
        \cmidrule(lr){2-3} \cmidrule(lr){4-5}
        \textbf{Method} &
        \textbf{\shortstack{GP\\{}[\si{\milli\meter}] $\downarrow$}} &
        \textbf{\shortstack{FS\\{}[\si{\centi\meter\per\second}] $\downarrow$}} &
        \textbf{\shortstack{CC\\{}[\si{\percent}] $\uparrow$}} &
        \textbf{\shortstack{AE\\{}[\si{\degree}] $\downarrow$}} \\
        \midrule
        RBF+Raw & $3.23 \pm 5.27$ & $30.8 \pm 41.5$ & $82.3 \pm 9.8$ & $\mathbf{1.82 \pm 0.77}$ \\
        RBF+DTW & $3.09 \pm 4.63$ & $26.1 \pm 37.7$ & $96.5 \pm 9.7$ & $1.89 \pm 0.73$ \\
        \OURMETHOD & $\mathbf{0.32 \pm 0.82}$ & $\mathbf{12.3 \pm 11.5}$ & $\mathbf{98.1 \pm 6.1}$ & $1.94 \pm 0.67$ \\
        \bottomrule
    \end{tabular*}
\end{table}

While blending reproduces the input cycles by construction, \OURMETHOD\ must reconstruct them through its learned representation. \tabref{tab:recorded_fit} shows that it reconstructs them accurately.

\begin{table}[t]
    \centering
    \caption{\textbf{Input Gait Cycle Reconstruction.} We report how accurately \OURMETHOD\ reconstructs the input gait cycles. Results are reported as mean $\pm$ standard deviation.}
    \label{tab:recorded_fit}
    \footnotesize
    \begin{tabular*}{\columnwidth}{@{\extracolsep{\fill}} ccccc @{}}
        \toprule
        \textbf{\shortstack{MPJAE\\{}[\si{\degree}] $\downarrow$}} &
        \textbf{\shortstack{RPE\\{}[\si{\milli\meter}] $\downarrow$}} &
        \textbf{\shortstack{ROE\\{}[\si{\degree}] $\downarrow$}} &
        \textbf{\shortstack{CA\\{}[\si{\percent}] $\uparrow$}} &
        \textbf{\shortstack{PRE\\{}[\si{\milli\hertz}] $\downarrow$}} \\
        \midrule
        $0.10 \pm 0.06$ & $0.7 \pm 0.4$ & $0.18 \pm 0.12$ & $99.9 \pm 1.1$ & $1.2 \pm 1.2$ \\
        \bottomrule
    \end{tabular*}
\end{table}

\begin{figure}[t]
  \centering
  \includegraphics[width=\columnwidth]{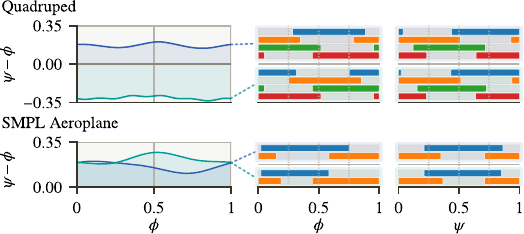}
  \caption{\textbf{Phase Alignment.} Two input gait cycles of the quadruped (top) and the SMPL humanoid (bottom, Aeroplane), before and after phase alignment. The left shows the phase difference $\psi-\phi$ over $\phi$, the right the foot contacts over $\phi$ (before) and $\psi$ (after). %The learned correction warps raw phase $\phi$ to shared phase $\psi$.
  }
  \label{fig:phase_alignment}
\end{figure}

\begin{figure}[t]
  \centering
  \includegraphics[width=\columnwidth]{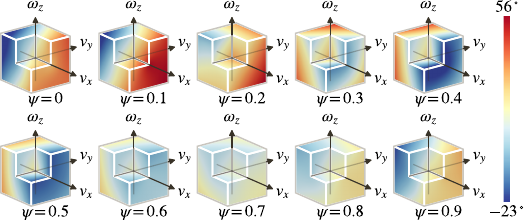}
  \caption{\textbf{Smoothness Across the Command Space.} Quadruped left hind knee pitch over the command space at ten learned phases $\psi$.}
  \label{fig:command_field}
\end{figure}

We visualize the learned phase warp and resulting contact alignment in \figref{fig:phase_alignment}, illustrating how \OURMETHOD\ aligns the input gait cycles. Additionally, \figref{fig:command_field} shows the quadruped's left hind knee pitch across commands and phases, highlighting the smooth variation of the generated references, which the accompanying video further illustrates.

\subsection{Gait Policy}
\label{sec:results_policy}
We compare \OURMETHOD{}'s RL gait policy against ReGAIL~\cite{boursin2024regail}, which extends adversarial motion priors (AMP)~\cite{peng2021amp} to velocity-conditioned gait control from a single demonstration. Since its discriminator matches distributions of state transitions, ReGAIL extends to multiple input gait cycles, so for a fair comparison we train it on transitions from all input cycles. Following ReGAIL, the discriminator observes body height and each link's rotation and velocity relative to its parent, making the learned motion style invariant to global position and heading. It observes deviations of the root's linear and turning velocities from their commanded values. We train our RL gait policy to track references generated by RBF blending with DTW, using the same rewards and replacing the latent code $\hat{\mathbf{z}}_t$ in the observation with the decoded reference.

We evaluate all three policies in simulation using the metrics introduced in \secref{sec:metrics}. For reconstruction, we roll out each policy at the input cycles' commands, divide each rollout into gait cycles between consecutive touchdowns, and compare each cycle with its input cycle using MPJAE, RPE, and ROE. For command tracking and contact consistency, we report LVE, TVE, and CC over the command grid.

As shown in \tabref{tab:dynamic_results}, \OURMETHOD\ outperforms ReGAIL across all metrics, achieving more accurate gait reconstruction and velocity tracking, as also illustrated in the accompanying video. Compared to a policy tracking RBF-blended references, \OURMETHOD\ follows velocity commands more accurately and produces more consistent contacts. Both policies reconstruct the input gait cycles similarly well, even though RBF blending reproduces them exactly by construction.

\begin{table}[t]
    \centering
    \caption{\textbf{Gait Policy Comparison.} We compare \OURMETHOD\ with ReGAIL and with a policy tracking RBF+DTW
    references in simulation. Results are reported as mean $\pm$ standard deviation.}
    \label{tab:dynamic_results}
    \footnotesize
    \setlength{\tabcolsep}{0pt}
    \begin{tabular*}{\columnwidth}{@{\extracolsep{\fill}} l ccc @{}}
        \toprule
        \textbf{Metric} & \textbf{ReGAIL} & \textbf{RBF+DTW} & \textbf{\OURMETHOD} \\
        \midrule
        \multicolumn{4}{@{}l}{\textit{Reconstruction}} \\
        \quad MPJAE [\si{\degree}] $\downarrow$ & $4.25 \pm 1.79$ & $\mathbf{2.94 \pm 0.97}$ & $3.03 \pm 1.15$ \\
        \quad RPE [\si{\milli\meter}] $\downarrow$ & $24.3 \pm 12.5$ & $19.1 \pm 9.9$ & $\mathbf{18.9 \pm 10.3}$ \\
        \quad ROE [\si{\degree}] $\downarrow$ & $2.38 \pm 1.17$ & $\mathbf{1.49 \pm 0.87}$ & $1.69 \pm 1.19$ \\
        \multicolumn{4}{@{}l}{\textit{Tracking and Consistency}} \\
        \quad LVE [\si{\centi\meter\per\second}] $\downarrow$ & $4.6 \pm 3.3$ & $2.9 \pm 2.0$ & $\mathbf{2.0 \pm 1.6}$ \\
        \quad TVE [\si{\degree\per\second}] $\downarrow$ & $0.09 \pm 0.10$ & $0.16 \pm 0.13$ & $\mathbf{0.07 \pm 0.06}$ \\
        \quad CC [\si{\percent}] $\uparrow$ & $93.5 \pm 11.5$ & $94.3 \pm 11.1$ & $\mathbf{95.9 \pm 9.8}$ \\
        \bottomrule
    \end{tabular*}
\end{table}

\subsection{Ablations}
\label{sec:ablations}
\begin{figure}[t]
  \centering
  \includegraphics[width=\columnwidth]{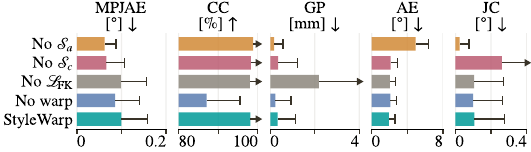}
  \caption{\textbf{Ablations.} \OURMETHOD\ against variants retrained without the anchor penalty $\mathcal S_a$, the command smoothness $\mathcal S_c$, the FK loss, or the learned phase warp. The CC axis starts at \SI{80}{\percent}. Arrows mark standard deviations beyond the axis.}
  \label{fig:ablation}
\end{figure}

We ablate the kinematic gait model, retraining variants with one component removed at a time: the anchor penalty $\mathcal S_a$, the command smoothness $\mathcal S_c$, the FK loss $\mathcal{L}_{\text{FK}}$, or the phase warp, in which case the model is conditioned on the raw phase. As shown in \figref{fig:ablation}, each component addresses a distinct failure mode. Without $\mathcal S_a$, the model fits the input cycles at their exact commands but collapses to an averaged gait between them. Without $\mathcal S_c$, joint positions vary abruptly across commands, increasing JC. Without the $\mathcal{L}_{\text{FK}}$, the feet penetrate the ground, increasing GP. Without the phase warp, contact patterns become less consistent across commands, as reflected by a lower CC. The accompanying video illustrates these effects on the quadruped.

\subsection{Hardware}
\label{sec:hardware}
We deploy \OURMETHOD\ policies on BDX, Olaf, and the quadruped, which transfer to hardware, as shown in the video.

%%%%%%%%%%%%%%%%%%%%%%%%%%%%%%%%%%%%%%%%%%%%%%%%%%%%%%%%%%%%%%%%%%%%%%%%%%%%%%%
\section{Conclusion}
\label{sec:conclusion}
We presented \OURMETHOD, a two-stage framework that turns a few gait cycles into stylized, velocity-controllable locomotion. A learned phase warp aligns cycles with different periods and contact timing, enabling a kinematic gait model to generate references across the command space. An RL policy conditioned on the model's latent code tracks these references. \OURMETHOD\ generates more plausible and consistent references than RBF blending, outperforms ReGAIL in simulation, and transfers to BDX, Olaf, and the quadruped on hardware.

A limitation of our approach is that all input gait cycles must share the same style. The accompanying video illustrates this with a kinematic gait model trained with the quadruped's backward walk replaced by a hop: for commands that combine backward motion with turning, the model blends the two styles into a mixture of walking and hopping that matches neither style. Similarly, providing multiple distinct gait examples for the same command introduces ambiguity in the solution.

Future work could extend the model to multiple styles through a style embedding~\cite{aurand2026walk}. Another direction is to jointly fine-tune the kinematic gait model and the RL policy through bilevel optimization~\cite{muller2026reactor} to further improve performance.

\section*{ACKNOWLEDGMENT}

Anthropic's Claude served as an editorial tool for language and consistency. All research content is the authors' own.

\bibliographystyle{IEEEtran}
\bibliography{IEEEabrv,references}

\end{document}